\documentclass[10pt,twocolumn,letterpaper]{article}
\usepackage[pagenumbers]{cvpr}
\usepackage[T1]{fontenc}
\usepackage{currfile}
\usepackage{multirow}
\usepackage{colortbl}
\usepackage{makecell}
\usepackage{microtype}
\usepackage{needspace}
\usepackage{algorithm}
\usepackage[noend]{algpseudocode}

\AtEndPreamble{%
  \crefname{algorithm}{Alg.}{Algs.}%
  \Crefname{algorithm}{Algorithm}{Algorithms}%
  \crefname{equation}{Eq.}{Eqs.}%
}
\newcommand{\para}[1]{\noindent\textbf{#1}\hspace{0.5em}}

\makeatletter
\g@addto@macro\normalsize{%
  \setlength{\abovedisplayskip}{6pt plus 2pt minus 3pt}%
  \setlength{\belowdisplayskip}{6pt plus 2pt minus 3pt}%
  \setlength{\abovedisplayshortskip}{1pt plus 2pt}%
  \setlength{\belowdisplayshortskip}{4pt plus 2pt minus 2pt}%
}
\makeatother

\definecolor{cvprblue}{rgb}{0.21,0.49,0.74}
\usepackage[breaklinks,colorlinks,allcolors=cvprblue]{hyperref}
\usepackage[capitalize,nameinlink]{cleveref}
\def\confName{CVPR}
\def\confYear{2027}
\title{Learning an Independent Repair Agent from Counterfactual Rollouts}
\author{%
Yancheng Li$^{1}$, Chengzhuo Tong$^{2}$, Xinyang Jiang$^{3}$, Zhipeng Xu$^{1}$, Mingkun Chang\\
Yushuo Guan$^{4}$, Yuanxing Zhang$^{4}$, Dongsheng Li$^{3}$, Zhengzhou Zhu$^{2}$, De Cheng$^{1}$, Nannan Wang$^{1}$\\[3pt]
{\normalsize $^{1}$Xidian University\quad $^{2}$Peking University}\\
{\normalsize $^{3}$Microsoft\quad $^{4}$Kuaishou Technology}
}
\hypersetup{pdftitle={Learning an Independent Repair Agent from Counterfactual Rollouts},pdfauthor={Yancheng Li, Chengzhuo Tong, Xinyang Jiang, Zhipeng Xu, Mingkun Chang, Yushuo Guan, Yuanxing Zhang, Dongsheng Li, Zhengzhou Zhu, De Cheng, Nannan Wang},pdfsubject={CORA preprint}}
\usepackage{stfloats}
\usepackage{placeins}
\usepackage{float}
\usepackage{multicol}
\makeatletter
\let\coraOrigSection\cvprsection
\let\coraOrigSubsection\cvprsubsection
\let\coraOrigSubsubsection\cvprsubsubsection
\def\cvprsection{\@startsection{section}{1}{\z@}{-7pt plus -1pt minus -1pt}{5pt}{\large\bf}}
\def\cvprsubsection{\@startsection{subsection}{2}{\z@}{-5pt plus -1pt minus -1pt}{3pt}{\elvbf}}
\def\cvprsubsubsection{\@startsection{subsubsection}{3}{\z@}{-4pt plus -1pt minus -1pt}{2pt}{\tenbf}}
\makeatother
\begin{document}
\flushbottom
\maketitle
\vspace{-8pt}
\begin{abstract}
Language model agents operating in long-horizon environments are prone to cascading errors, where a single flawed decision can derail an entire trajectory. Existing methods often retrain the executor to improve decisions, coupling task solving with error correction. Others use auxiliary critics and verifiers to guide decisions but leave the actual repair to the same executor. In this work, we argue that error correction should be treated as an independent capability, handled by a dedicated maintenance agent rather than embedded into the executor or reduced to external scoring. To this end, we introduce the Consequence-Grounded Repair Agent (CORA), a framework for learning a repair agent from counterfactual rollouts. Working alongside an executor held fixed during online repair, the agent locates critical states, directly generates replacement actions, and anticipates how its proposed repairs will alter downstream environmental outcomes before committing to them. Supervised by paired terminal outcomes and real environmental consequences, CORA learns to distinguish genuinely beneficial repairs from superficial modifications; during deployment, a benefit- and risk-aware mechanism selectively applies interventions based on expected realizable gains and computational costs. Verified repairs can also be distilled into the executor to improve its underlying policy. Experiments across AppWorld, the Berkeley Function Calling Leaderboard (BFCL), WebArena, and OSWorld demonstrate the effectiveness of CORA in selective trajectory repair and policy improvement.

\end{abstract}
\section{Introduction}
\label{sec:intro}
Long-horizon language agents solve tasks through sequences of interdependent tool actions. Although most steps are routine, critical decisions can strongly affect the final outcome. At these states, the executor may struggle to recover from mistakes on its own. Choosing the wrong action may undo earlier progress or propagate errors through the remaining trajectory. This makes improving action selection at critical states important for task success.

\begin{figure}[!t]
\centering
\includegraphics[width=\linewidth]{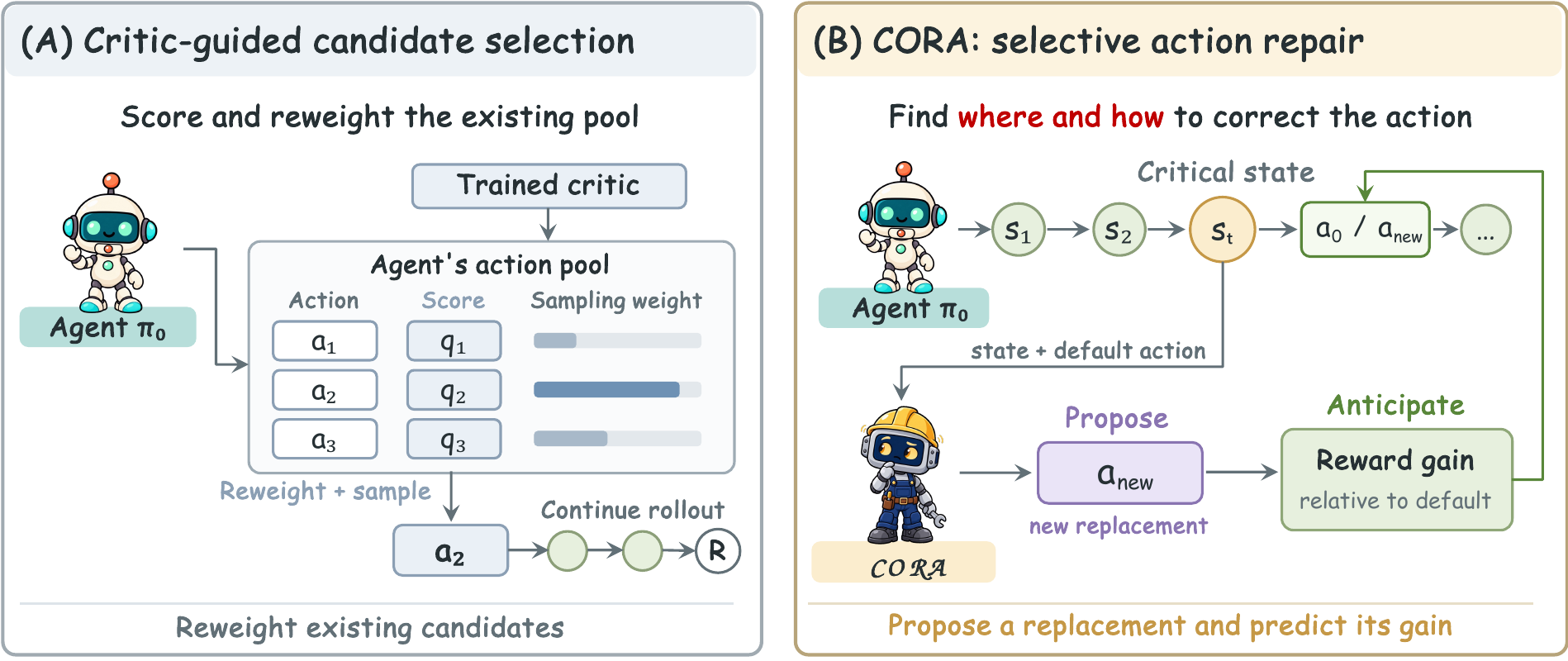}
\caption{\textbf{Critic-guided selection versus CORA.} Critics reweight the executor's candidate actions. CORA identifies critical states, proposes replacements, and predicts their downstream gain. $R$ denotes terminal task reward.}
\label{fig:intro-overview}
\end{figure}

A major line of work improves consequential decisions by fine-tuning the executor itself. Credit-assignment methods attribute delayed outcomes to individual steps and update the executor accordingly~\cite{vineppo,gigpo,spo}. However, repair data collected from critical states may cover only a narrow set of failures. Fine-tuning on such limited supervision can overfit observed cases and interfere with the general instruction-following and tool-use capabilities needed across tasks. New failure patterns may then require further updates to the same policy, coupling targeted repair with the executor's general execution ability.

A complementary line of work uses external critics to score or rank candidate actions~\cite{dae,dwm,agentrm}. As Fig.~\ref{fig:intro-overview} illustrates, these methods rely on actions from the executor or a search procedure; if the pool lacks a beneficial candidate, scoring cannot supply one. They also typically do not identify the critical states where intervention is most valuable. Critique-and-retry likewise leaves action generation to the original executor. These limitations motivate a dedicated repair agent that independently identifies intervention opportunities and generates and evaluates replacement actions.

\begingroup\clubpenalty=10000
We therefore introduce \textbf{CORA}, a dedicated repair agent learned from counterfactual rollouts and deployed alongside a general-purpose executor. CORA unifies three capabilities: \emph{Locate} identifies where intervention is worthwhile, \emph{Generate} directly produces executable candidate actions, and \emph{Anticipate} estimates their downstream benefit and immediate execution risk. The executor acts by default, while CORA intervenes when the predicted benefit justifies the computational cost and the execution risk is acceptable. Selected replacement actions are dispatched through the native action interface, after which the executor continues from the executed action and real feedback. This enables direct trajectory repair without online counterfactual environment rollouts or an additional critique-to-action turn.\par
\endgroup

\begin{figure}[!t]
\centering
\includegraphics[width=\linewidth]{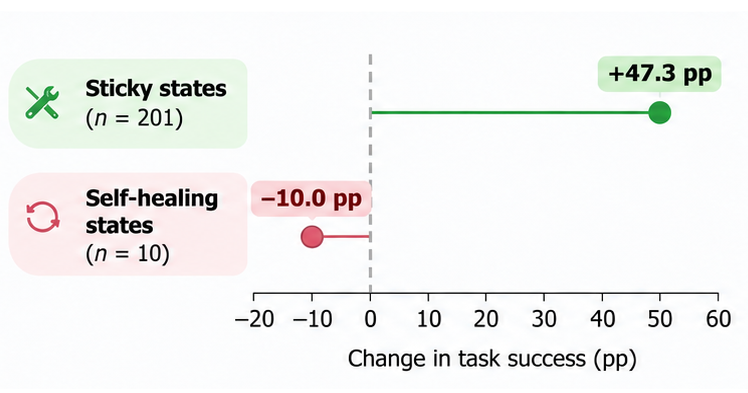}
\caption{\textbf{The importance of choosing critical states.} Pilot teacher repair helps sticky (default fails; $n=201$) but harms self-healing (default recovers; $n=10$) states. These unequal cohorts are not training labels.}
\label{fig:pilot}
\end{figure}

We aim to equip CORA with the ability to locate \emph{critical states}, at which the executor may struggle to recover on its own and a replacement action can substantially advance the task toward success (Fig.~\ref{fig:pilot}). To achieve this, we need training examples that reveal how different action choices at the same state affect the eventual task outcome. We therefore construct a dataset of \emph{counterfactual paired rollouts}. For each sampled pre-action state, we restore the same environment snapshot and interaction history, execute the default action or a candidate action, and let the same executor, with fixed parameters, complete each branch using its own real observations. Candidates come first from the executor; if none is beneficial, a teacher replaces the final candidate slot without enlarging the bank. Repeated rollouts estimate each candidate's terminal gain relative to the default, while recording real post-action observations and execution errors.

\needspace{2\baselineskip}
These paired executions support a unified training framework for Locate, Generate, and Anticipate. All branch outcomes, including harmful and neutral candidates, supervise gain and risk estimation, while independently verified beneficial actions provide targets for Generate. The measured gains and computational costs of the repair process supervise Locate, teaching CORA to identify states where intervention is worthwhile. This connects the decision to intervene with the repair agent's ability to produce a useful replacement action, grounding all three capabilities in real execution outcomes.

Our contributions are summarized as follows:
\begin{itemize}
    \item \textbf{Independent repair agent:} a dedicated agent that locates critical states, directly generates executable candidate actions, and anticipates their consequences without relying on the executor's candidate pool at inference.
    \item \textbf{Counterfactual paired rollouts and unified training:} a data-construction and learning framework that compares candidate actions with the default action from the same state, using terminal outcomes and real environmental feedback to jointly train Locate, Generate, and Anticipate.
    \item \textbf{Experimental validation:} experiments on AppWorld, BFCL, WebArena, and OSWorld demonstrate CORA's effectiveness across tool-use and visual-interaction tasks, with controlled comparisons establishing its advantages over matched alternatives.
\end{itemize}

\begin{figure*}[!t]
\centering
\includegraphics[width=0.98\textwidth]{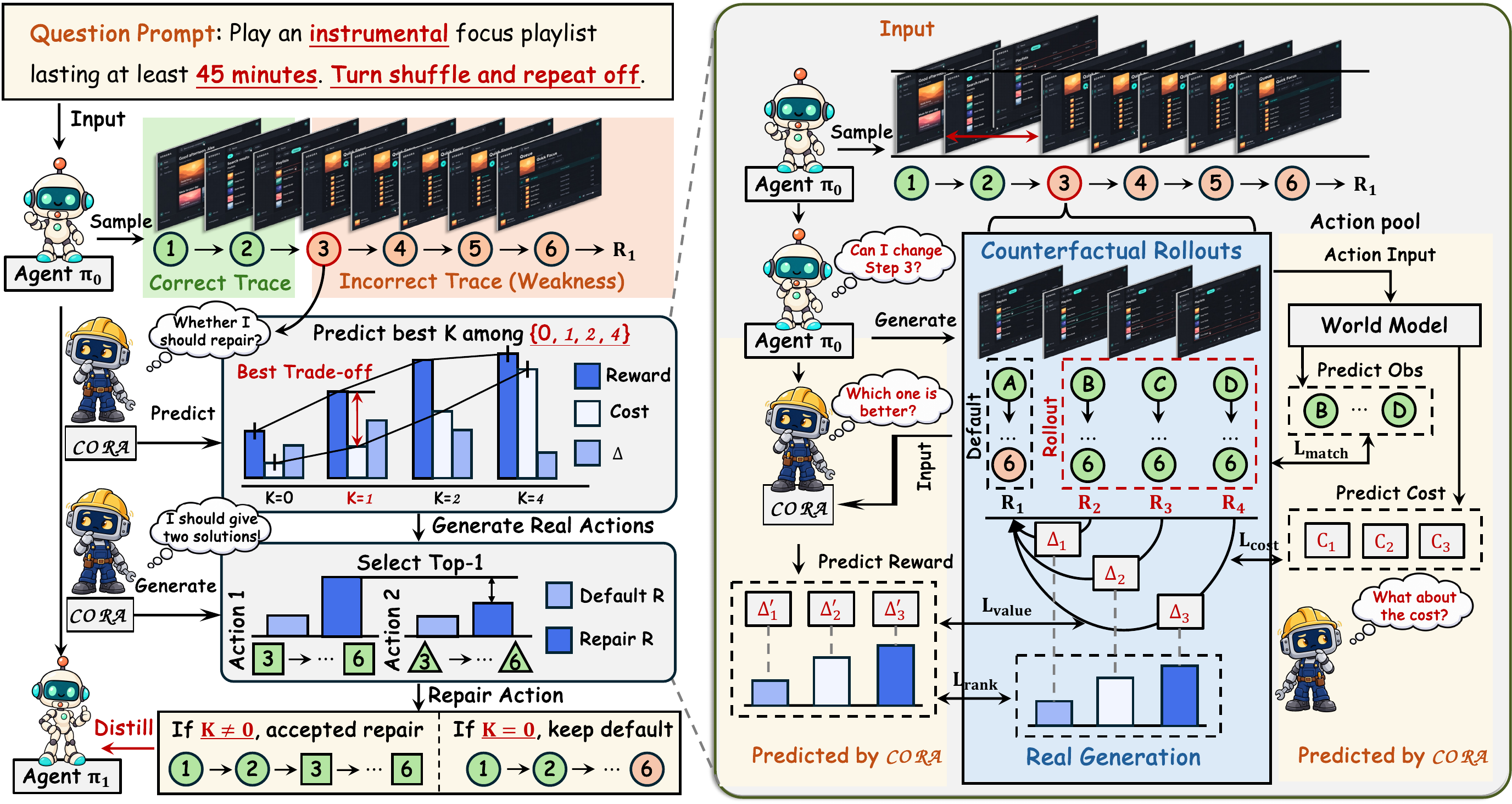}
\caption{\textbf{CORA: selective trajectory repair from counterfactual rollouts.}
\emph{Left:} Locate selects a proposal budget $K$; $K>0$ requests candidates; Anticipate either accepts a feasible replacement or retains the default. The executor then continues from the retained or substituted action; distillation is optional. \emph{Right:} Offline paired rollouts supervise latent effect matching, terminal gain, action ranking, and cost. The labels \emph{World Model} and \emph{Predict Obs} refer to latent training supervision rather than online screenshot generation.}
\label{fig:intro-framework}
\end{figure*}

\section{Related Work}
\label{sec:related}
\para{Credit assignment and policy learning.} Rollout policy improvement compares actions under a common continuation policy~\cite{tesauro1996rollout}; VinePPO, GiGPO, SPO, and direct advantage estimation derive credit from sampled continuations, repeated states, segments, or trajectories~\cite{vineppo,gigpo,spo,dae}. These methods typically use credit to optimize the executor. CORA instead uses default-relative repair credit to train an independent agent that decides when to intervene and which replacement action to apply, while also providing verified actions for later policy distillation.

\para{Predictive action evaluation and agent repair.} Predictive planning for web agents uses action-conditioned outcomes, while DWM learns action-distinguishing representations for candidate evaluation~\cite{webdreamer,wma,dwm}. ReAct and Reflexion guide decisions through intermediate reasoning and feedback~\cite{react,reflexion}, while tree search explores continuations~\cite{tot,lats}. WAC combines predicted outcomes with feedback-based repair~\cite{wac}, and AEWM edits reasoning--action continuations~\cite{aewm}. CausalFlow generates validated counterfactual repair pairs~\cite{bonagiri2026causalflow}, whereas TwinCheck accepts trace-grounded negative-twin replacements after evidence and verification checks~\cite{dai2026twincheck}; both highlight the value of verified repairs. CORA trains a budgeted online generation-and-selection policy from paired default/candidate executions under a shared continuation policy, identifies when the executor may recover on its own, and directly generates executable alternatives rather than only ranking the executor's candidates.

\Needspace{2\baselineskip}
\para{When to intervene and what to retain.} Value-of-computation reasoning asks whether search justifies its cost~\cite{hay2012}; DIAL shows that the same uncertainty signal may predict either the benefit or harm of additional compute~\cite{li2026dial}. Executor-dependent repair evaluation motivates labels collected under the actual continuation policy~\cite{liao2026repairs}. Selective prediction and held-out calibration guide intervention decisions~\cite{selective,ltt}. ReST, critique-based training, and CARE transfer verified behavior into an adapted policy~\cite{rest2023,caft,jiang2026care}. CORA uses Locate to allocate repair computation according to expected gain and cost, screens candidate execution risk separately, and recalibrates after executor distillation. The intervention outcome depends on whether Generate produces valid proposals, whether Anticipate accepts a candidate, and whether the executor could recover by itself. Locate learns the complete repair process's gain and cost, including rejected proposals and fallback.

\Needspace{14\baselineskip}
\section{CORA: Consequence-Grounded\texorpdfstring{\\}{ }Repair Agent}
\label{sec:method}
CORA trains an independent repair agent on paired counterfactual outcomes with the executor fixed. Its capabilities are \emph{Locate} (choose when to intervene and the proposal budget), \emph{Generate} (produce executable replacements), and \emph{Anticipate} (estimate default-relative gain and immediate risk; Fig.~\ref{fig:intro-framework}).

\para{Problem formulation.} Consider an episodic task with instruction $\mathcal I$, environment state $x_t$, and observable pre-action context $h_t=(\mathcal I,o_{\le t},a_{<t},\mathcal S_t)$, where $o$ denotes observations, $a$ past actions, and $\mathcal S_t$ the permitted action schema. A fixed executor $\pi_0$ proposes $a_t^0=\pi_0(h_t)$. The repair agent $\mathcal R_\theta$ either retains that action or substitutes a valid $a_t^*$; $\pi_0$ then continues from the resulting observation. The objective is greater expected terminal task reward (utility) $R\in[0,1]$ subject to intervention cost and immediate execution risk. CORA observes only $(h_t,a_t^0)$ online; the restorable $x_t$ and future counterfactual outcomes are used only offline. Henceforth we suppress $t$ and write $h$, $x$, $a^0$, and $\pi=\pi_0$ for the fixed continuation policy.

\para{Why both helpful and harmful replacements?}
An error flag alone leaves repair value uncertain: the executor may recover, and a replacement may worsen the outcome. We therefore collect \emph{positive}, \emph{neutral}, and \emph{negative} branches from the \emph{same} decision state. Verified positives teach executable repairs; neutral and negative branches capture natural recovery, harmful replacements, and wasted computation. Locate learns the gain of the entire \emph{realizable} repair process, rather than an error probability, so intervention depends on attainable benefit.

\subsection{Inference workflow}
\label{sec:workflow}
Given the observable context $h$ and default action $a^0$, \emph{Locate} outputs repair-process gain $\hat B_K$, uncertainty $\hat s_{B,K}$, and cost $\hat C_K$ for each $K\in\{0,1,2,4\}$; it selects $K^*$, with $K^*=0$ retaining $a^0$. \emph{Generate} maps $(h,a^0,K^*)$ to up to $K^*$ schema-valid replacement actions $\mathcal A$. For each $a^i\in\mathcal A$, \emph{Anticipate} maps $(h,a^0,a^i)$ to default-relative terminal gain $\mu_i$, uncertainty $s_i$, and immediate-error risk $p_\theta(h,a^i)$; it dispatches the best feasible candidate or keeps $a^0$. The executor continues normally, without online future observations or environment branches.

\para{Locate: decide whether to request repair.}
Locate predicts repair-process gain: the terminal gain of the Generate--Anticipate process, including failures and fallback (Fig.~\ref{fig:pilot}). This accounts for the executor's ability to recover without intervention. For budgets $\mathcal K=\{0,1,2,4\}$, it predicts gain $\hat B_K$, uncertainty $\hat s_{B,K}$, and incremental cost $\hat C_K$:
\begin{equation}
\begin{split}
\bar B_K&=\hat B_K-q^B_{1-\alpha}\hat s_{B,K},\\
K^*&=\arg\max_{K\in\mathcal K}[\bar B_K-\rho\hat C_K].
\end{split}
\label{eq:budget}
\end{equation}
Here $\hat B_K$ estimates the full repair process's expected default-relative terminal gain $B_K$ (Eq.~\ref{eq:B}), $\hat s_{B,K}$ its uncertainty, and $\bar B_K$ its conservative lower bound. The estimate $\hat C_K$ is the incremental token cost, and $\rho$ is its trade-off coefficient. Held-out families calibrate the residual quantile $q^B_{1-\alpha}$ at miscoverage level $\alpha$. Setting $\bar B_0=\hat C_0=0$ makes a non-positive maximum retain $a^0$, with zero ties favoring $K=0$. Full-task accounting includes common Locate overhead.

\begin{figure}[!t]
\centering
\includegraphics[width=\linewidth]{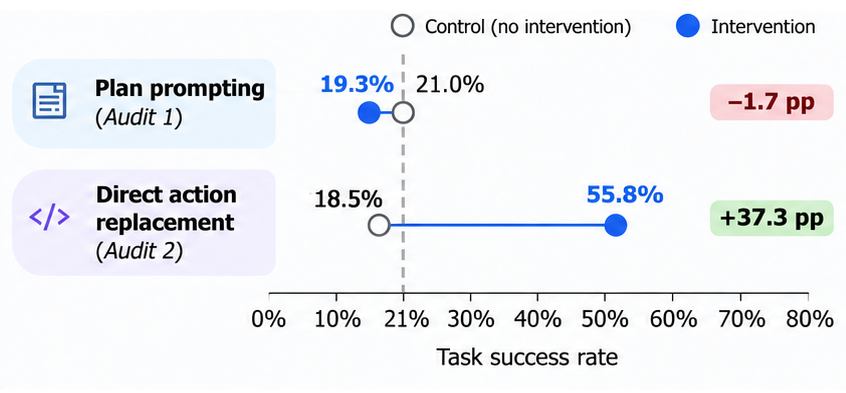}
\caption{\textbf{The effects of different intervention methods.} Plan prompting supplies a repair plan for the executor to translate into an action; direct action replacement supplies the executable action itself. Each uses its own no-intervention control in a separate diagnostic cohort.}
\label{fig:intervention-methods}
\end{figure}

\para{Generate: propose executable candidate actions.}
Direct action replacement removes the executor's plan-to-action translation turn (Fig.~\ref{fig:intervention-methods}). For $K^*>0$, Generate samples $\mathcal A=\{a^1,\ldots,a^{K^*}\}\sim P_{\theta,K^*}(\cdot\mid h,a^0)$. The candidates are complete, schema-validatable tool calls or structured operations; $K^*$ excludes the default action. Anticipate may reject every proposal, in which case $a^0$ is retained. Otherwise one action is dispatched through the native interface and the unchanged executor continues. Neither offline teacher nor counterfactual environment rollouts are used online.

\para{Anticipate: assess benefit and execution risk.}
Critic-guided action selection ranks available candidates by estimated returns. Anticipate evaluates the \emph{effect of replacing} the executor's default action: paired counterfactual continuations supervise each proposal's terminal gain over $a^0$ and immediate execution risk. These estimates determine whether to execute the replacement or retain the default. A scorer and uncertainty head predict:
\begin{equation}
\begin{split}
\mu_i&=g_\theta(h,a^i)-g_\theta(h,a^0),\\
s_i&=s_\theta(h,a^0,a^i)>0,\qquad
\underline\Delta_i=\mu_i-q_{1-\alpha}s_i.
\end{split}
\label{eq:lcb-gain}
\end{equation}
Candidate and Locate calibration use separate held-out residual quantiles: $q_{1-\alpha}$ applies to candidate-level gain, whereas $q^B_{1-\alpha}$ applies to process-level gain. Immediate-error risk $p_\theta(h,a)$ is filtered by $p_\theta(h,a^i)\leq p_{\rm lim}=\min(p_{\max},p_\theta(h,a^0)+\delta_r)$, combining an absolute ceiling and a default-relative margin. CORA dispatches the feasible candidate of greatest $\underline\Delta_i$ only if it exceeds the validation-selected $\kappa$; otherwise it retains $a^0$. Marginal quantiles calibrate candidate scores; the final dispatch margin is selected on held-out families.

\subsection{Counterfactual rollout data construction}
\label{sec:paired}
\para{State Selection and Counterfactual Branching}
Offline construction uses 678 source task instances and 10,080 base paired continuations. At error-prone \emph{pre-action} checkpoints, we restore the same state $x$ and observed context $h$~\cite{liu2026replay}, execute either the default or candidate action, and continue with the fixed executor. Candidates first come from the executor's top-ranked complete actions. If none is verified beneficial, a \textbf{Qwen3.8-Max}~\cite{qwen38max} (API ID \texttt{qwen3.8-max}) proposal replaces the \emph{last candidate slot}, with at most one teacher call per unresolved checkpoint. This substitution preserves the base ledger size. Only independently verified beneficial teacher actions enter the positive set. Error cues guide offline sampling, not online intervention; neither the teacher, the hidden state $x$, nor future outcomes are used online. Confirmations and process-label renewal are counted separately.

\Needspace{2\baselineskip}
\para{Action-level targets.}
For terminal utility $R\in[0,1]$, the controlled intervention changes the action while keeping the continuation policy fixed:
\begin{equation}
\Delta^\pi(x,a^i,a^0)
=\mathbb E[R\mid x,a^i,\pi]-\mathbb E[R\mid x,a^0,\pi].
\label{eq:credit}
\end{equation}
With $M_b$ offline screening continuations \emph{per branch} ($M_b=3$ for AppWorld, BFCL, and WebArena; $M_b=2$ for OSWorld),
\begin{equation}
\bar R_i=\frac{1}{M_b}\sum_{m=1}^{M_b}R_{i,m},\qquad
\tilde\Delta_i=\bar R_i-\bar R_0^{(i)}.
\label{eq:paired-gain}
\end{equation}
Here $\bar R_0^{(i)}$ is the matched default-branch mean for candidate $i$; the base ledger repeats the default branch for each candidate slot. The gain includes subsequent executor recovery; $M_b$ is an offline repeat count, distinct from online proposal budget $K$. Beneficial, neutral, and harmful tuples $(h,a^0,a^i,\tilde\Delta_i,o_i^+,e_i)$ enter $\mathcal D_{\rm act}$; $o_i^+$ and $e_i$ are the first post-action observation and immediate error. Default-versus-default repeats estimate noise band $\epsilon_R$. Generate uses $\mathcal D_+$, whose independently confirmed gain has a lower confidence bound above $\epsilon_{\rm ver}$. Positive confirmation uses eight fresh continuations per selected/default branch, including teacher candidates. Post-action observations are supervision targets only.

\para{Process-level targets.}
After initializing Generate and Anticipate, we evaluate their actual process without teacher fallback. For selector $d_\theta$, including rejection and default fallback,
\begin{equation}
B_K(x,a^0)=\mathbb E_{\mathcal A\sim P_{\theta,K}}
\left[\Delta^\pi\!\left(x,d_\theta(h,a^0,\mathcal A),a^0\right)\right].
\label{eq:B}
\end{equation}
Repair-process gain measures the benefit the deployed generator and selector realize, including their mistakes. Independent continuations confirm selected/default gain $\tilde B_K$; generation and scoring measure $C_K$. Harmful selections remain in the labels, and fallback contributes zero gain. Cross-fitting excludes each labeled fold's families from generator and selector training. These records form $\mathcal D_{\rm loc}$; fitting, validation, calibration, and testing use disjoint task families.

Thus $\mathcal D_{\rm loc}$ teaches intervention value, $\mathcal D_+$ teaches beneficial candidate actions, and $\mathcal D_{\rm act}$ teaches action gains, risks, and effects.

\subsection{Learning the repair capabilities}
\label{sec:training}
Only the repair agent is updated; its shared representation connects three targets:

\para{Locate.}
Given $(h,a^0,K)$, Locate fits repair-process gain and uncertainty with Gaussian negative log-likelihood and cost with Huber loss: $\mathcal L_{\rm loc}=\lambda_b\mathcal L_{\rm benefit}+\lambda_c\mathcal L_{\rm cost}$.

\para{Generate.}
Generate minimizes token-level negative log-likelihood $\mathcal L_{\rm generate}=\mathcal L_{\rm gen}$ on verified beneficial candidates in $\mathcal D_+$, conditioned on $(h,a^0)$. Harmful and inconclusive candidates are excluded from imitation.

\para{Anticipate: gains, risks, and observed effects.}
All signed branches supervise gain/uncertainty ($\mathcal L_{\rm value}$), within-state ranking ($\mathcal L_{\rm rank}$), and immediate errors ($\mathcal L_{\rm err}$). For each same-state candidate $i$, let $u_i=f_\theta(h,a^i)$ denote its predicted latent effect and $v_i=f_{\rm obs}(o_i^+)$ the \emph{frozen} embedding of the actual next observation. The latter is a textual tool result or a screenshot-bearing web/desktop observation, not a decoded future screenshot. With cosine similarity $c_{ij}=\operatorname{cos}(u_i,v_j)$, we train
\begin{equation}
\mathcal L_{\rm match}=-\sum_{i:|\mathcal N_i|>0}
\log\frac{e^{c_{ii}/\tau}}{e^{c_{ii}/\tau}+\sum_{j\in\mathcal N_i}w_{ij}e^{c_{ij}/\tau}}.
\label{eq:match-main}
\end{equation}
Negatives $\mathcal N_i$ are distinct-effect branches from the \emph{same pre-action state} with $|\tilde\Delta_i-\tilde\Delta_j|>\epsilon_R$. Their weights are $w_{ij}=1+\alpha_{\rm m}\min\{(|\tilde\Delta_i-\tilde\Delta_j|-\epsilon_R)_+/s_R,w_{\max}\}$, where $\alpha_{\rm m}$ sets contrast sensitivity, $s_R$ scales return differences, $w_{\max}$ clips the weight increment, and $(z)_+=\max(z,0)$. The contrastive temperature is $\tau$. Each action, including a harmful one, matches \emph{its own} observed effect; utility labels teach which effect is beneficial. Full CORA applies these contrast-sensitive weights to both $\mathcal L_{\rm match}$ and $\mathcal L_{\rm rank}$. We also independently switch Match and Rank weights to uniform values ($w_{ij}=1$) to isolate their contributions (Table~\ref{tab:visual-factorial}). The combined loss is $\mathcal L_{\rm repair}=\mathcal L_{\rm loc}+\mathcal L_{\rm gen}+\lambda_v\mathcal L_{\rm value}+\lambda_r\mathcal L_{\rm rank}+\lambda_e\mathcal L_{\rm err}+\lambda_m\mathcal L_{\rm match}$.

\para{Joint schedule and relabeling.}
Four family-disjoint folds supply out-of-fold Generate--Anticipate process labels for Locate. Two joint epochs are run, with fresh process labels after the first epoch; a 20\% held-out fitting-family partition then provides final Locate-head labels, followed by recalibration on disjoint families. Because $B_K$ depends on the current generator and selector, stale labels are not treated as fixed across policy updates. All verification and label renewal happen offline.

\para{Optional executor distillation.}
Independently verified beneficial replacements may train a separate executor $\pi_1$: accepted actions are mixed 1:1 with retained demonstrations and trained with masked imitation plus Kullback--Leibler (KL) regularization toward $\pi_0$. Adapted executors require fresh process labels and calibration; online-only results keep the executor frozen.

\brokenpenalty=10000
\widowpenalty=10000
\section{Experiments}
\label{sec:experiments}

\subsection{Experimental Setup}
\label{sec:experimental-setup}
\para{Benchmarks and models.}
We evaluate AppWorld task-goal completion (TGC), BFCL v3 multi-turn correctness, and WebArena/OSWorld task success rate (SR)~\cite{appworld,bfcl,bfclprotocol,webarena,osworld}. To compare repair methods without conflating them with executor learning, controlled tool-use experiments hold a Qwen2.5-14B group relative policy optimization (GRPO) executor fixed and use a separate Qwen3-8B repair agent. Visual experiments freeze Qwen3-VL-4B executor checkpoints post-trained following Holo2-4B for WebArena and GUI-Owl-1.5-4B-Instruct for OSWorld, respectively~\cite{holo2modelcard,guiowl2026}. Each separate 4B CORA repair agent starts from a copy of the corresponding post-trained checkpoint and is trained independently to improve the frozen executor through online repair. All controlled variants share task manifests, seeds, stopping limits, and action schemas, without executor distillation.

\para{Implementation details.}
The online proposal budget is $K\in\{0,1,2,4\}$. The offline pool contains 678 source tasks and 10,080 base paired continuations (three repeats per branch for AppWorld/BFCL/WebArena, two for OSWorld), with eight additional confirmation repeats for verified positives. Four family-disjoint folds yield Locate labels refreshed across two joint epochs; fit, validation, calibration, and test families are disjoint. Three evaluation blocks share seeds (eight repeats per tool task, three per visual task); block standard deviations (SDs) summarize variation across blocks. Online tokens include proposal/Locate costs but exclude offline teacher and verification.

\para{Main comparison: purpose and table reading.}
Table~\ref{tab:main} asks whether CORA is useful across executor scales and visual tasks. Panel (a) groups methods by executor scale (7B, 14B, or 30B): zero-shot is an untrained-for-task executor, GRPO is executor training, and CORA combines online repair with verified-action distillation. \emph{Avg./score} denotes an average or reported score; \emph{Best} is best-of-budget, with dashes for unreported results. For reported averages and best scores, AgentEvolver uses avg@8/best@8, CuES avg@8, and CoEvolve greedy decoding. The $^\dagger$ 30B external rows use Qwen3-30B-A3B; the $^\ddagger$ 14B GRPO reference also appears in AgentEvolver. Panels (b,c) compare CORA with published 4B-scale visual agents on WebArena and OSWorld (distinct from VisualWebArena). On the updated 7B AppWorld setting, CORA raises GRPO TGC from 23.3\% to 26.8\% (Best: 42.9\% to 47.5\%), and controlled comparisons below isolate the contribution of online repair.

\newsavebox{\CoraPanelA}
\newsavebox{\CoraPanelB}
\newsavebox{\CoraPanelC}
\newlength{\CoraTableHeight}
\newlength{\CoraRightHeight}
\begin{table*}[t]
\centering
\caption{\textbf{Tool-use results and web/desktop reference comparisons.}}
\label{tab:main}
\begingroup
\setlength{\tabcolsep}{2.0pt}
\renewcommand{\arraystretch}{1.10}
\sbox{\CoraPanelA}{%
\begin{minipage}{0.615\textwidth}
\fontsize{7.7}{9.4}\selectfont
\textbf{(a) AppWorld and BFCL}\par\vspace{3pt}
\begin{tabular*}{\linewidth}{@{\extracolsep{\fill}}llrrrr@{}}
\toprule
\textbf{Executor} & \textbf{Setting} & \multicolumn{2}{c}{\textbf{AppWorld TGC}} & \multicolumn{2}{c}{\textbf{BFCL multi-turn}}\\
\cmidrule(lr){3-4}\cmidrule(l){5-6}
& & Avg./score & Best & Avg./score & Best\\
\midrule
\multirow{5}{*}{Qwen2.5-7B}
& zero-shot & 1.8 & 5.6 & 29.8 & 42.4 \\
& AgentEvolver~\cite{agentevolver} & \textbf{32.4} & \textbf{51.2} & 57.9 & 69.0 \\
& CoEvolve: full~\cite{coevolve} & 28.0 & -- & 61.5 & -- \\
& GRPO & 23.3 & 42.9 & 64.1 & 72.6 \\
& \textbf{CORA} & 26.8 & 47.5 & \textbf{64.7} & \textbf{82.0} \\
\midrule
\multirow{5}{*}{Qwen2.5-14B}
& zero-shot & 18.0 & 31.4 & 41.6 & 54.1 \\
& GRPO$^\ddagger$ & 46.1 & 61.5 & 68.6 & 74.3 \\
& AgentEvolver~\cite{agentevolver} & 48.7 & 69.4 & 66.5 & \textbf{76.7} \\
& CuES~\cite{cues} & 45.54 & -- & 43.00 & -- \\
& \textbf{CORA} & \textbf{51.6} & \textbf{73.2} & \textbf{71.3} & 75.6 \\
\midrule
\multirow{4}{*}{Qwen3-30B$^\dagger$}
& zero-shot & 31.55 & -- & 43.50 & -- \\
& CoEvolve~\cite{coevolve} & 54.76 & -- & 67.00 & -- \\
& GRPO & 48.7 & 59.7 & 76.6 & 81.5 \\
& \textbf{CORA} & \textbf{55.4} & \textbf{75.9} & \textbf{81.1} & \textbf{87.4} \\

\bottomrule
\end{tabular*}
\end{minipage}}
\sbox{\CoraPanelB}{%
\begin{minipage}{0.355\textwidth}
\fontsize{7.7}{9.4}\selectfont
\textbf{(b) WebArena: 4B references}\par\vspace{3pt}
\begin{tabular*}{\linewidth}{@{\extracolsep{\fill}}lr@{}}
\toprule
\textbf{Method} & \textbf{SR (\%)}\\
\midrule
Decision Heads-4B~\cite{clickheads2026} & 13.8\\
OpenWebRL-4B-SFT~\cite{openwebrl2026,webharbor2026} & 26.1\\
OpenWebRL-4B~\cite{openwebrl2026,webharbor2026} & 20.4\\
WebHarbor-4B~\cite{webharbor2026} & 28.8\\
Holo2-4B~\cite{holo2modelcard} & 41.0\\
\midrule
\textbf{CORA (ours)} & \textbf{46.7}\\
\bottomrule
\end{tabular*}
\end{minipage}}
\sbox{\CoraPanelC}{%
\begin{minipage}{0.355\textwidth}
\fontsize{7.7}{9.4}\selectfont
\textbf{(c) OSWorld: 4B references}\par\vspace{3pt}
\begin{tabular*}{\linewidth}{@{\extracolsep{\fill}}lr@{}}
\toprule
\textbf{Method} & \textbf{SR (\%)}\\
\midrule
Step-GUI-4B~\cite{stepgui2025} & 31.9\\
Holo2-4B~\cite{holo2modelcard} & 37.7\\
Youtu-VL-4B~\cite{youtuvl2026} & 38.8\\
GUI-Owl-1.5-4B~\cite{guiowl2026} & 48.2\\
\midrule
\textbf{CORA (ours)} & \textbf{56.4}\\
\bottomrule
\end{tabular*}
\end{minipage}}
\setlength{\CoraTableHeight}{\dimexpr\ht\CoraPanelA+\dp\CoraPanelA\relax}
\setlength{\CoraRightHeight}{\dimexpr\ht\CoraPanelB+\dp\CoraPanelB+\ht\CoraPanelC+\dp\CoraPanelC+10pt\relax}
\ifdim\CoraRightHeight>\CoraTableHeight
  \setlength{\CoraTableHeight}{\CoraRightHeight}
\fi
\noindent
\raisebox{-\height}{\usebox{\CoraPanelA}}\hfill
\raisebox{-\height}{%
  \vbox to \CoraTableHeight{%
    \offinterlineskip
    \hbox{\usebox{\CoraPanelB}}%
    \vfil
    \hbox{\usebox{\CoraPanelC}}%
    \kern0pt
  }}
\par\vspace{5pt}
\begin{minipage}{\textwidth}
\fontsize{7.2}{8.6}\selectfont
\textit{Notes.} All scores are percentages; dashes mean unreported. CORA in (a) includes both online repair and distillation. Methods are grouped by comparable executor scale (7B, 14B, or 30B); (b,c) compare published 4B-scale visual agents.
\end{minipage}
\endgroup
\end{table*}

\begin{table*}[!t]
\centering
\captionsetup{skip=3pt}
\caption{\textbf{Visual action--effect matching and factorized weighting ablations.} (a) WebArena/OSWorld task success under the same frozen visual executor; (b) independent Match/Rank loss-weight switches on AppWorld with the executor fixed.}
\label{tab:visual-factorial}
\vspace{1pt}
\begin{minipage}[t]{.51\textwidth}
\centering\vspace{0pt}
\textbf{(a) Visual effect-supervision ablation}\par\vspace{3pt}
\fontsize{8.2}{9.2}\selectfont
\setlength{\tabcolsep}{4pt}\renewcommand{\arraystretch}{1.05}
\begin{tabular*}{\linewidth}{@{\extracolsep{\fill}}lrr@{}}
\toprule
\textbf{Variant} & \textbf{WebArena SR (\%)} & \textbf{OSWorld SR (\%)}\\
\midrule
No effect matching & 45.3 & 54.9\\
Uniform Match + Rank & 46.0 & 55.6\\
Utility-weighted Match only & 46.4 & 56.0\\
Utility-weighted Rank only & 46.2 & 55.8\\
\textbf{Full CORA (both)} & \textbf{46.7} & \textbf{56.4}\\
\bottomrule
\end{tabular*}
\end{minipage}\hfill
\begin{minipage}[t]{.46\textwidth}
\centering\vspace{0pt}
\textbf{(b) Match Weight $\times$ Rank Weight}\par\vspace{3pt}
\fontsize{8.2}{9.2}\selectfont
\setlength{\tabcolsep}{3.0pt}\renewcommand{\arraystretch}{1.05}
\begin{tabular*}{\linewidth}{@{\extracolsep{\fill}}llrr@{}}
\toprule
\textbf{Match} & \textbf{Rank} & \textbf{TGC (\%)} & \textbf{Regret}$\downarrow$\\
\midrule
Uniform & Uniform & 49.9 & 0.094\\
Utility & Uniform & 50.2 & 0.087\\
Uniform & Utility & 50.1 & 0.090\\
\textbf{Utility} & \textbf{Utility} & \textbf{50.4} & \textbf{0.080}\\
\bottomrule
\end{tabular*}
\end{minipage}
\par\vspace{3pt}
\begin{minipage}{.99\textwidth}\fontsize{7.65}{8.75}\selectfont
\textit{Notes.} Match/Rank: uniform or return-contrast-weighted loss; TGC and SR are percentages, and Regret is lower-is-better terminal-return regret.
\end{minipage}
\vspace{-4pt}
\end{table*}

\subsection{Independent Online Repair}
\begin{table}[!t]
\centering
\fontsize{7.2}{8.7}\selectfont
\captionsetup{skip=3pt}
\setlength{\tabcolsep}{2.3pt}\renewcommand{\arraystretch}{1.14}
\caption{\textbf{Online accuracy at matched inference budgets} (\%).}
\label{tab:cost-matched}
\begin{tabular*}{\columnwidth}{@{\extracolsep{\fill}}lrrrrr@{}}
\toprule
\textbf{Benchmark} & \textbf{Tok. (k)} & \textbf{Exec.} & \textbf{Critic} & \textbf{Editor} & \textbf{CORA}\\
\midrule
AppWorld TGC & $\sim$300 & 46.1 & 48.1 & 49.2 & \textbf{50.4}\\
BFCL multi-turn & $\sim$225 & 68.6 & 69.5 & 69.9 & \textbf{70.6}\\
WebArena SR & $\sim$296 & 40.0 & 42.6 & 44.4 & \textbf{46.7}\\
OSWorld SR & $\sim$826 & 49.1 & 51.6 & 54.0 & \textbf{56.4}\\
\bottomrule
\end{tabular*}
\par\vspace{2pt}\begin{minipage}{0.99\columnwidth}\fontsize{7.0}{8.25}\selectfont
\textit{Notes.} Tok. is the approximate full-task token budget; Exec. is a lower-cost reference.
\end{minipage}
\end{table}

\para{Does independent repair help at comparable inference cost?}
Table~\ref{tab:cost-matched} holds the executor fixed: \emph{Exec.} is the executor alone, \emph{Critic} uses executor resampling and return scoring, \emph{Editor} uses action editing and an error trigger, and \emph{CORA} selects interventions by process gain and risk. All critic controls receive the same paired counterfactual data, including terminal returns, relative gains, immediate errors, and observed effects; the effect-supervised critic uses identical matching targets. \emph{Tok. (k)} is full-task tokens in thousands. On AppWorld, CORA reaches 50.4\% TGC versus 49.2\% for the matched editor at about 300k tokens. This comparison isolates online repair with matched source data and model capacity, keeping the executor fixed.

\para{What does optional distillation add?}
Unlike Table~\ref{tab:cost-matched}, Table~\ref{tab:main}(a) includes both online repair and distillation of verified replacements into the executor.

\subsection{Generate and Anticipate: Action Quality}
\begin{figure*}[!t]
\noindent\begin{minipage}[t]{0.47\textwidth}
\vspace{0pt}

\centering
\includegraphics[width=\linewidth]{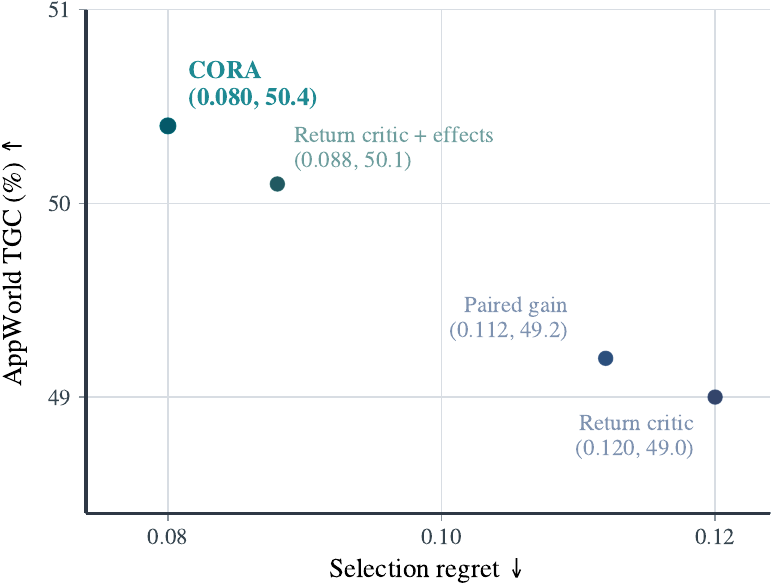}
\captionof{figure}{\textbf{Anticipate: selection quality and task success.} Points show mean selection regret and AppWorld TGC over three paired training/evaluation blocks; upper left is better. Scorers share counterfactual branches, backbone, update budget, and candidate bank; both effect-supervised variants share matching targets. The original Qwen2.5-14B executor is frozen, with online repair and no distillation.}
\label{fig:credit-grounding}
\end{minipage}\hfill
\begin{minipage}[t]{0.51\textwidth}
\vspace{0pt}

\centering\fontsize{7.15}{8.25}\selectfont
\captionsetup{skip=3pt}
\setlength{\tabcolsep}{4.0pt}\renewcommand{\arraystretch}{1.07}
\captionof{table}{\textbf{Controlled repair, teacher, and effect-supervision ablations.} Qwen2.5-14B on AppWorld with the executor fixed.}
\label{tab:main-ablations}
\begin{tabular}{@{}lrrr@{}}
\toprule
\multicolumn{4}{@{}l}{\textit{(a) Repair capability ablations}}\\
\textbf{Variant} & \textbf{TGC (\%)} & \textbf{Tokens (k)} & \textbf{Harm (\%)}\\
\midrule
\textbf{Full CORA} & \textbf{50.4} & 300.0 & \textbf{4.0}\\
Without Locate & 49.7 & 334.0 & 6.0\\
Without Generate & 48.6 & \textbf{297.8} & 6.3\\
Without Anticipate & 48.9 & 299.2 & 8.1\\
\midrule
\multicolumn{4}{@{}l}{\textit{(b) Offline teacher fallback}}\\
\textbf{Training fallback} & \textbf{TGC (\%)} & \textbf{Pos. (\%)} & \textbf{Call cap/1k}\\
\midrule
No teacher fallback & 49.1 & 42.1 & 0\\
Executor re-sample & 49.5 & 45.2 & 579\\
\textbf{Qwen3.8-Max (1/state)} & \textbf{50.4} & \textbf{50.6} & 579\\
\midrule
\multicolumn{4}{@{}l}{\textit{(c) Anticipate: action-effect supervision}}\\
\textbf{Auxiliary target} & \textbf{TGC (\%)} & \textbf{Regret} & \textbf{BFCL (\%)}\\
\midrule
No effect matching & 49.2 & 0.112 & 69.8\\
Observation reconstruction & 49.5 & 0.105 & 70.0\\
Uniform effect matching & 49.9 & 0.094 & 70.2\\
\textbf{Utility-sensitive matching} & \textbf{50.4} & \textbf{0.080} & \textbf{70.6}\\
\bottomrule
\end{tabular}
\vspace{2pt}
\begin{minipage}{\linewidth}\footnotesize \textit{Notes.} Without Locate: error-triggered, accept all edits; Without Generate: executor proposals; Locate/Anticipate retained; Without Anticipate: Locate active, accept all edits. Harm: harmful executed replacements; Pos.: verified positive candidate rate; Regret: default-relative selection regret (lower is better). Call cap/1k is a proposal-budget ceiling; positive counts are observed, while actual API calls are not reported here. \end{minipage}
\end{minipage}
\end{figure*}

\para{Are executable proposals and verified positives necessary?}
To test proposal quality, we compare Generate with executor resampling and plan prompting at matched states, candidate slots, and generation budget; the metrics are verified-positive rate and action validity. In the \emph{Without Generate} ablation, the frozen executor itself proposes replacement candidates using the same slots; Locate and Anticipate remain active. Figure~\ref{fig:intervention-methods} uses distinct pilot cohorts. Table~\ref{tab:main-ablations}(a) reports controlled ablations under the same fixed executor, with task success, full-task tokens, and harmful replacements. \emph{Without Locate} uses an error trigger and executes proposed edits without Anticipate rejection, whereas \emph{Without Anticipate} keeps Locate. This error-triggered configuration raises cost from 300k to 334k tokens per task and harmful replacements from 4.0\% to 6.0\%.

\para{Does teacher fallback change the quality of training examples?}
Table~\ref{tab:main-ablations}(b) tests no fallback, extra executor resampling, and an offline Qwen3.8-Max proposal replacing the final executor slot when no candidate is verified beneficial; the bank size and base ledger are unchanged. \emph{Pos.} is the rate of training states with verified beneficial candidates; \emph{Call cap/1k} is the proposal-call ceiling per 1,000 states, not metered usage. Verification and update budgets are fixed. Qwen3.8-Max increases verified-positive state coverage from 42.1\% without fallback to 50.6\%, measuring training-data quality rather than online teacher access.

\para{What does Anticipate learn from the same rollouts?}
Figure~\ref{fig:credit-grounding} compares scorers using the same candidate bank and paired rollouts, with ranking and risk filtering fixed. \emph{Return critic} predicts absolute terminal returns and subtracts the default estimate; \emph{paired gain} predicts this difference directly. Here \emph{+ effects} adds latent matching between actions and real post-action observations. Thus, \emph{Return critic + effects} learns absolute returns plus matching, while \emph{CORA} learns paired gain plus the same matching targets. The axes show selection regret ($\downarrow$) and AppWorld TGC ($\uparrow$); Table~\ref{tab:main-ablations}(c) isolates the matching contribution.

\para{Do matching and ranking weights each matter?}
Table~\ref{tab:visual-factorial} tests action-effect supervision on screenshot-based tasks. Panel (a) reports SR under absent, uniform, and utility-weighted matching. Panel (b) varies \emph{Match} and \emph{Rank} weights independently, measuring AppWorld TGC and default-relative \emph{Regret}$\downarrow$ with the same executor and candidates. Utility weighting of both objectives yields the highest TGC and lowest selection regret among the tested settings, supporting their complementary roles.

\subsection{Locate: Where Is Repair Worthwhile?}
\begin{figure*}[!t]
\centering
\includegraphics[width=0.96\textwidth]{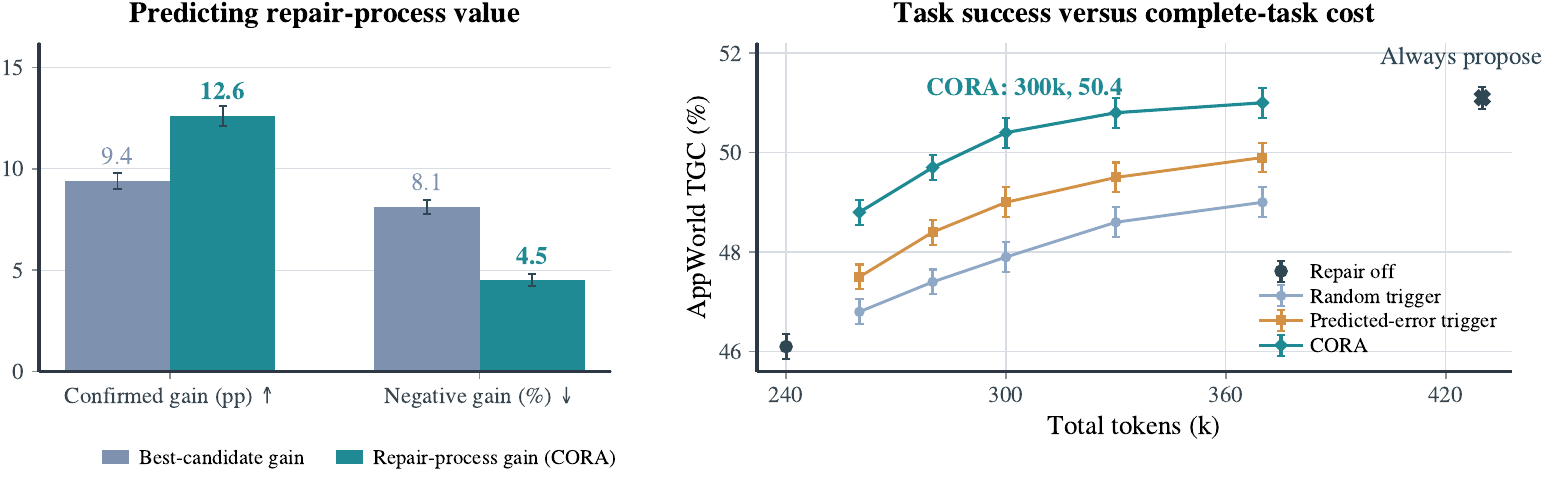}
\captionsetup{skip=3pt}
\caption{\textbf{Choosing the right state.} \textbf{Left:} Offline process-value gating versus best-candidate gating at 18\% state selection. \textbf{Right:} AppWorld task success versus complete-task token cost.}
\label{fig:locate-combined}
\end{figure*}

\para{Why predict the value of the repair process?}
Figure~\ref{fig:locate-combined} (left) contrasts best-candidate gain with \emph{realizable} Generate--Anticipate process gain at the same offline state-selection fraction. The horizontal groups are confirmed improvement/request ($\uparrow$) and harmful switches ($\downarrow$); colored bars identify the selection target. Process-value supervision improves both outcomes because it accounts for generation failures, rejection, and fallback. The selection fraction refers to offline states; online triggers are evaluated in the right panel.

\para{When is selective intervention worth its cost?}
The right panel compares AppWorld TGC against full-task tokens across trigger policies. \emph{Always propose} requests candidates at every error trigger but still lets Anticipate reject them; \emph{Without Locate} executes the proposed edits without this filter. Always propose reaches 51.1\% at 430k tokens versus CORA's 50.4\% at 300k, spending 43\% more tokens for a 0.7-point gain. This illustrates how Locate balances attainable success with computation. Web/desktop diagnostics use separate settings.

\subsection{Transfer across Websites and Applications}
\label{sec:heldout-generalization}
\begin{table*}[!t]
\centering
\fontsize{8.2}{9.5}\selectfont
\captionsetup{skip=3pt}
\caption{\textbf{WebArena site-wise ablation and transfer (\% success).} ID and OOD splits use the same frozen Qwen3-VL-4B executor; OOD excludes target-site tasks from repair training.}
\label{tab:webarena-sites}
\setlength{\tabcolsep}{4.0pt}\renewcommand{\arraystretch}{1.0}
\begin{tabular*}{\textwidth}{@{\extracolsep{\fill}}lrrrrrrr@{}}
\toprule
\multirow{2}{*}{\textbf{Method}} & \multicolumn{6}{c}{\textbf{WebArena website / task category}} & \multirow{2}{*}{\textbf{All}}\\
\cmidrule(lr){2-7}
 & \textbf{Shopping} & \textbf{Admin} & \textbf{GitLab} & \textbf{Reddit} & \textbf{Map} & \textbf{Multi-site} & \\
\midrule
\multicolumn{8}{@{}l}{\textbf{(a) In-domain (ID) --- site represented in repair training}}\\
\midrule
Executor only & 40.1 & 37.6 & 32.2 & 42.5 & 56.0 & 36.0 & 40.0 \\
Matched editor & 45.0 & 41.6 & 37.6 & 47.5 & 58.8 & 38.6 & 44.4 \\
CORA w/o Locate & 45.1 & 42.9 & 38.7 & 46.8 & 59.1 & 39.1 & 44.9 \\
CORA w/o Generate & 44.1 & 41.5 & 36.8 & 46.0 & 58.1 & 38.5 & 43.7 \\
CORA w/o Anticipate & 44.8 & 42.0 & 37.9 & 46.5 & 58.7 & 39.0 & 44.4 \\
\textbf{CORA (full)} & \textbf{47.1} & \textbf{44.5} & \textbf{40.1} & \textbf{49.1} & \textbf{60.6} & \textbf{41.4} & \textbf{46.7} \\
\midrule
\rowcolor[gray]{0.93}\multicolumn{8}{@{}l}{\textbf{(b) Out-of-domain (OOD) --- target website excluded from repair training}}\\
\midrule
Executor only & 40.1 & 37.6 & 32.2 & 42.5 & 56.0 & -- & 40.2 \\
Matched editor & 43.0 & 39.5 & 35.4 & 44.3 & 57.5 & -- & 42.6 \\
CORA w/o Locate & 43.5 & 40.4 & 36.0 & 44.7 & 58.0 & -- & 43.2 \\
CORA w/o Generate & 41.6 & 38.5 & 34.1 & 42.9 & 56.3 & -- & 41.4 \\
CORA w/o Anticipate & 42.1 & 39.1 & 34.7 & 43.7 & 56.9 & -- & 42.0 \\
\textbf{CORA (full)} & \textbf{45.9} & \textbf{42.4} & \textbf{37.2} & \textbf{45.8} & \textbf{60.0} & -- & \textbf{45.0} \\
\bottomrule
\end{tabular*}
\par\vspace{3pt}
\begin{minipage}{0.995\textwidth}\fontsize{7.45}{8.7}\selectfont
\textit{Notes.} ID covers 812 tasks (including multi-site); OOD covers 764 single-site tasks. ``w/o Locate'' uses error-triggered proposals without Anticipate filtering; ``w/o Anticipate'' retains Locate. No row uses executor distillation.
\end{minipage}

\end{table*}

\para{Does repair generalize beyond its training websites?}
Table~\ref{tab:webarena-sites} asks whether repair transfers across websites with a frozen Qwen3-VL-4B executor. Rows compare the executor, matched editor, component ablations, and CORA without distillation; columns report website-level SR and the task-weighted \emph{All}. The in-domain (ID) setting has 812 tasks, while out-of-domain (OOD) leave-one-website-out evaluation excludes target-site training and multi-site tasks (764 tasks), making aggregate denominators different. On OOD sites, CORA reaches 45.0\% aggregate SR versus 42.6\% for the matched editor, supporting transfer beyond the training websites.

\para{Scope of the transfer evidence.}
Table~\ref{tab:main}(b,c) compares published visual-agent results at the same 4B parameter scale.

\FloatBarrier
\newpage
\Needspace{4\baselineskip}
\section{Conclusion}
CORA learns independent trajectory repair from paired counterfactual rollouts. Locate estimates when repair warrants its cost, Generate proposes executable replacements, and Anticipate predicts their default-relative gains and immediate risks. Together, they balance attainable improvement with computation, retaining the default when modification is unsafe or unhelpful. Results on AppWorld, BFCL, WebArena, and OSWorld support the approach across tool-use and visual tasks, while verified repairs enable optional executor distillation. Online repair currently keeps the executor fixed and requires no environment branching. Future work will investigate whether the repair agent and executor can co-evolve through continual adaptation, refreshing counterfactual supervision and intervention decisions as both policies improve across evolving tasks and failure patterns.

\clearpage
\makeatletter
\let\cvprsection\coraOrigSection
\let\cvprsubsection\coraOrigSubsection
\let\cvprsubsubsection\coraOrigSubsubsection
\makeatother
\setlength{\floatsep}{8pt plus 2pt minus 2pt}
\setlength{\textfloatsep}{8pt plus 2pt minus 2pt}
\setlength{\dblfloatsep}{8pt plus 2pt minus 2pt}
\setlength{\dbltextfloatsep}{8pt plus 2pt minus 2pt}
\vspace{-7pt}
\section*{LLM Usage Statement}
\vspace{-3pt}
ChatGPT assisted with reference checking, manuscript editing, figure and table preparation, and LaTeX typesetting. The authors are responsible for the methods, results, references, and claims.

{\small\bibliographystyle{ieeenat_fullname}\bibliography{main}}
\end{document}